\documentclass[conference,a4paper]{IEEEtran}
\usepackage[T1]{fontenc}
\usepackage[utf8]{inputenc}
\usepackage{amsmath,graphicx,booktabs,array,microtype}
\usepackage[superscript,nomove]{cite}
\usepackage{tikz}
\usetikzlibrary{arrows.meta,positioning,fit}
\usepackage[hidelinks]{hyperref}
\makeatletter
\renewcommand\@biblabel[1]{#1.}
\def\tagform@#1{\maketag@@@{#1}}
\makeatother
\usepackage{url}
\tikzset{b/.style={draw=black!65,rounded corners=2pt,fill=blue!6,align=center,font=\footnotesize,minimum height=9mm,inner sep=3pt},
p/.style={b,fill=orange!12},a/.style={-{Stealth[length=2mm]},draw=black!70}}

\title{Resolving Ambiguity in Unmarked Urdu Text: A Compact Convolutional Tagger with Lexical Priors for Offline Diacritic Restoration}
\author{\IEEEauthorblockN{Muhammad Mahwiz Khalil}}

\begin{document}
\maketitle
{\small\bfseries\noindent\textit{Abstract.} Urdu is ordinarily written without short vowel marks, which leaves pronunciation and meaning ambiguous for learners and for speech systems. This research presents Zabar Mini, abbreviated as ZM, a compact diacritic restoration system that joins a character level convolutional tagger of 159,824 parameters with word level pronunciation evidence while preserving every base letter of the input. The neural component is trained from scratch on densely annotated text, a pronunciation lexicon and naturally marked editorial writing. Experiments are conducted on a dense test set of 34,441 letters and on 6,120 short vowels supplied in editorial text. The full decoding style achieves 93.48\% letter accuracy and 87.58\% exact word accuracy, and lexical evidence adds 4.11 points over the neural tagger alone, while the prose style recovers 80.44\% of editorial short vowels. In conclusion, the findings indicate that a small tagger supported by lexical priors can restore Urdu diacritics offline with 93.48\% letter accuracy, although unfamiliar words remain difficult and an independent blind evaluation is still required.\par\smallskip
\noindent\textit{Index Terms.} Urdu, diacritic restoration, sequence labelling, convolutional networks, lexical priors, low resource languages\par}

\section{Introduction}
Urdu uses a Perso Arabic script in which short vowels and related phonological marks are optional and normally omitted. Fluent readers recover them from context, whereas learners and computational systems often cannot. A single written form may therefore correspond to more than one pronunciation. Recent work on Urdu speech synthesis emphasises that accurate pronunciation modelling remains a central difficulty,\cite{shahid} and recent analysis of large language models reports basic errors of grammar and semantics in generated Urdu.\cite{adeeba} Diacritic restoration addresses one part of this problem by recovering the missing marks without altering the underlying spelling.

However, a practical restoration system must satisfy more than a single accuracy figure. It should leave the source text intact, operate on long documents and remain small enough to run without a network connection. Furthermore, Urdu annotation is scarce and inconsistent: dense corpora mark nearly every position, while editorial writing marks only the positions an author considered necessary. This research investigates whether a compact tagger, assisted by lexical evidence and trained on both kinds of annotation, can meet these requirements.

\subsection{Contributions}
The first contribution of ZM is a compact convolutional architecture with a main head for complete mark bundles and an auxiliary head that learns only from supplied vowels, so that unmarked positions in sparse text are never treated as evidence against a mark. The second contribution is a decoding layer that combines neural scores with empirical word patterns and pronunciation candidates, together with several marking styles for different reading needs.

The third contribution of ZM is an inference procedure that processes long documents in bounded blocks and verifies that the base text is unchanged. In addition, a component ablation with paired significance estimates, a threshold analysis, an error analysis and a comparative analysis are reported, and the model is implemented both in ONNX and as a standalone browser application.

\section{Related Work}
\subsection{Statistical Foundations for Urdu}
Automatic diacritization for Urdu was studied by Ali and Hussain, who combined statistical modelling with several linguistic knowledge sources.\cite{ali} Their work introduced the corpus, lexicon and test material that support the present research, and it reported an accuracy of 95.37\% under its own protocol. That figure is not directly comparable with the results reported here because the scoring procedures differ.

Nevertheless, the study established an important principle: word knowledge and contextual statistics are complementary. This principle motivates the hybrid design of ZM, in which a neural network supplies contextual predictions and lexical tables supply evidence for familiar words.

\subsection{Neural Sequence Models}
Building on such statistical approaches, later research treated diacritic restoration as a neural sequence task. Alqahtani and colleagues showed that convolutional networks offer an efficient alternative to recurrent models,\cite{alqahtani} which is directly relevant to a system intended for modest devices. Byte level sequence to sequence models such as ByT5 removed the need for language specific tokenization.\cite{byt5}

Furthermore, recent studies have adapted ByT5 to diacritic restoration. Koshur Diacritizer applies it to Kashmiri, another language written in a Perso Arabic script, and adds verification that preserves the base letter sequence.\cite{koshur} Similarly, Yo-ByT5 reports a diacritic error rate of 10.14\% on a Yor\`ub\'a benchmark.\cite{yobyt5} In contrast to generative models, a character tagger such as ZM can only insert marks, so preservation of the source follows from its design.

\subsection{Diacritics in Speech Technology}
Moreover, the value of restored diacritics extends beyond reading. Marew and colleagues propose constrained decoding to restore diacritics in Arabic speech transcripts efficiently.\cite{marew} The KSAA 2026 shared task likewise addresses Arabic speech dictation with automatic diacritization,\cite{ksaa} where the winning system fine tunes a multimodal text and speech model.\cite{thaka}

Consequently, a lightweight text based restorer is a useful preprocessing candidate for speech pipelines, a view consistent with Urdu work comparing phonemized and romanized inputs for synthesis.\cite{shahid} The present research does not measure any downstream speech task, so this application remains a motivation rather than a demonstrated result.

\subsection{Resources and Research Gap}
However, progress in speech and reading applications depends on annotated resources. For Urdu, the material of Ali and Hussain provides dense annotation,\cite{alirepo} while the Makhzan corpus provides editorial writing with naturally occurring marks.\cite{makhzan} Makhzan is also listed on the Hugging Face Hub, although this research uses the original repository.

Taken together, the statistical, neural and resource studies above leave a gap: compact Urdu restoration that runs offline, preserves the source exactly and is evaluated against both dense and sparse annotation. ZM is designed to address this gap.

\section{Dataset}
\subsection{Dataset Description}
Three kinds of material are used. The dense corpus and pronunciation lexicon originate from the work of Ali and Hussain.\cite{alirepo} After three overlapping segments are removed, the dense material yields 1,271 training segments with 27,599 whitespace tokens and 140 development segments. The fixed test set contains 531 segments and 10,143 tokens, of which 34,441 letters and 9,487 words are scored. Filtering the lexicon yields 151,903 entries.

The second source is Makhzan,\cite{makhzan} from which 25,904 training excerpts, 3,177 development excerpts and 4,157 test excerpts are selected. The test excerpts come from 323 files and supply 6,120 short vowels for scoring. Splits are separated by file, although this does not guarantee separation by author. Table~\ref{t:data} summarises the partitions.

\begin{table}[!t]\centering\small
\caption{Data partitions.}\label{t:data}
\begin{tabular}{lrr}\toprule
Partition & Dense segments & Editorial excerpts\\\midrule
Training & 1,271 & 25,904\\
Development & 140 & 3,177\\
Test & 531 & 4,157\\\bottomrule
\end{tabular}\end{table}

\subsection{Data Transformation}
Each annotated string is converted into two aligned sequences: the base characters and the marks attached to them. Every letter receives one of twelve classes covering the blank label, zabar, zer, pesh, jazm, shadda, shadda with each short vowel and the three forms of tanween. Lexicon rows are reconstructed into the same representation after misaligned, overlong and non Urdu entries are rejected. Variant Arabic code points are mapped to common Urdu forms for feature lookup only, and the user text itself is never normalised.

Each character is then encoded by its identity, its distance from the preceding word boundary and its distance from the following boundary, with both distances capped at seven. In editorial data, loss is computed only where a short vowel or shadda is supplied. Excerpts are deduplicated, and training excerpts sharing sequences of seven words with held out editorial material are removed.

\section{Methodology}
\subsection{Problem Formulation}
Restoration is formulated as character level sequence labelling. Given an unmarked character string $c_1,\dots,c_n$, the system predicts a mark class $y_i\in K$ for every Urdu letter and copies all other characters unchanged, where $K$ is the set of twelve classes. Because the output is assembled by inserting marks into the input, removal of the predicted marks recovers the original base text. Marks already present are retained, including incorrect ones.

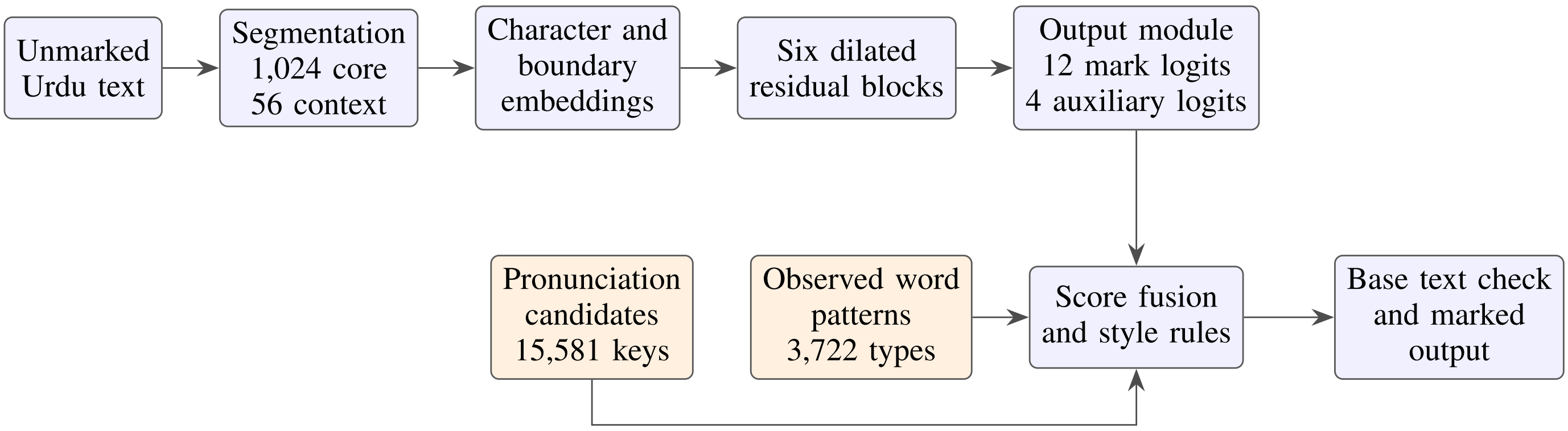
\begin{figure*}[t]\centering
\resizebox{\textwidth}{!}{\begin{tikzpicture}[node distance=5mm and 5mm]
\node[b](in){Unmarked\\Urdu text};
\node[b,right=of in](seg){Segmentation\\1,024 core\\56 context};
\node[b,right=of seg](feat){Character and\\boundary\\embeddings};
\node[b,right=of feat](tcn){Six dilated\\residual blocks};
\node[b,right=of tcn](head){Output module\\12 mark logits\\4 auxiliary logits};
\node[b,below=12mm of head](fuse){Score fusion\\and style rules};
\node[p,left=of fuse](emp){Observed word\\patterns\\3,722 types};
\node[p,left=of emp](lex){Pronunciation\\candidates\\15,581 keys};
\node[b,right=8mm of fuse](out){Base text check\\and marked\\output};
\draw[a](in)--(seg);\draw[a](seg)--(feat);\draw[a](feat)--(tcn);\draw[a](tcn)--(head);
\draw[a](head)--(fuse);\draw[a](emp)--(fuse);
\draw[a](lex.south) -- ++(0,-4mm) -| (fuse.south);
\draw[a](fuse)--(out);
\end{tikzpicture}}
\caption{Architecture of the complete ZM system. Shaded orange modules hold lexical priors.}\label{f:system}
\end{figure*}

The decision combines a neural logit $z_{ik}$ with observed pattern evidence $e_{ik}$ and candidate evidence $g_{ik}$:
\begin{equation}
\hat{y}_i=\arg\max_{k\in K}\; z_{ik}+10\,e_{ik}+5\,g_{ik}.
\end{equation}
Separating the three terms allows each contribution to be measured and permits different marking styles from one trained network. Figure~\ref{f:system} presents the complete system.

\subsection{Network Architecture}
The input representation concatenates a character embedding of 48 dimensions with two boundary embeddings of 8 dimensions each, giving 64 channels. Six residual blocks follow, with dilation factors 1, 1, 2, 4, 8 and 12. Each block applies batch normalisation, a dilated convolution of kernel width five, a second batch normalisation, a GELU activation, dropout of 0.13 and a pointwise convolution, after which the block input is added and padding positions are masked. The receptive field on each side is twice the sum of the dilations, which gives 56 characters.

\begin{figure*}[t]\centering
\resizebox{\textwidth}{!}{\begin{tikzpicture}[node distance=3.5mm and 4mm]
\node[b](ch){Character\\embedding 48};
\node[b,below=of ch](lf){Left distance\\embedding 8};
\node[b,below=of lf](rt){Right distance\\embedding 8};
\node[b,right=7mm of lf](cat){Concat\\64};
\node[b,right=of cat](bn1){Batch\\norm};
\node[b,right=of bn1](conv){Dilated conv\\width 5\\dilation $d$};
\node[b,right=of conv](bn2){Batch\\norm};
\node[b,right=of bn2](act){GELU\\dropout};
\node[b,right=of act](pw){Pointwise\\conv};
\node[b,right=of pw,circle,minimum height=6mm](add){$+$};
\draw[a](ch.east)--(cat);\draw[a](lf)--(cat);\draw[a](rt.east)--(cat);
\foreach \x/\y in {cat/bn1,bn1/conv,conv/bn2,bn2/act,act/pw,pw/add}{\draw[a](\x)--(\y);}
\draw[a](cat.north) -- ++(0,9mm) -| (add.north);
\node[draw=black!50,dashed,fit=(bn1)(add),inner sep=5pt,label={[font=\footnotesize]below:Residual block repeated six times with $d$ equal to 1, 1, 2, 4, 8, 12}](blk){};
\node[b,below=14mm of add](tail){Batch norm\\conv 80\\GELU, dropout};
\node[b,left=of tail](main){Main head\\12 classes};
\node[b,below=of main](aux){Auxiliary head\\4 classes};
\draw[a](add)--(tail);\draw[a](tail)--(main);\draw[a](tail.south)|-(aux.east);
\end{tikzpicture}}
\caption{Layer structure of the ZM convolutional tagger.}\label{f:net}
\end{figure*}
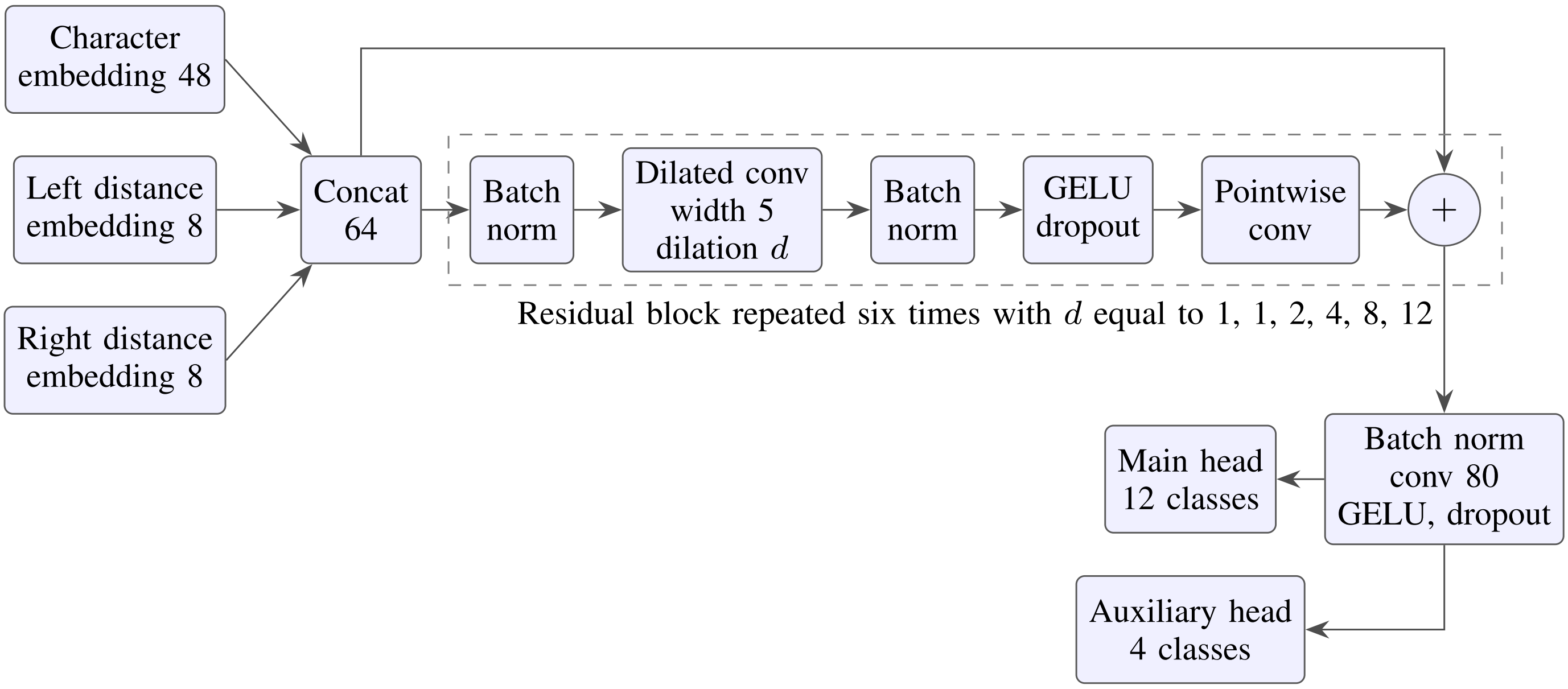

The output module applies batch normalisation, expands to 80 channels and produces sixteen values per character. Twelve values form the main head for mark bundles and four form the auxiliary head for zabar, zer, pesh and shadda. The complete network has 159,824 trainable parameters. Figure~\ref{f:net} details these layers.

\subsection{Training Objective and Optimisation}
The training objective combines three cross entropy terms,
\begin{equation}
L=L_{d}+0.13\,L_{a}+0.10\,L_{s},
\end{equation}
where $L_d$ is the main head loss on dense and lexicon examples, $L_a$ is the auxiliary head loss at supplied editorial marks and $L_s$ is a main head loss at supplied short vowels in editorial text. Early training places greater weight on lexicon examples, and after 48\% of the updates the proportion shifts toward running dense text.

\begin{figure}[!t]\centering\includegraphics[width=\linewidth]{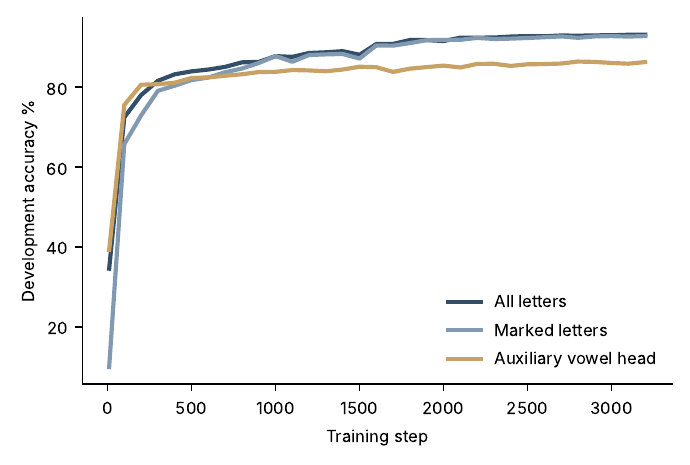}
\caption{Development accuracy during training.}\label{f:train}\end{figure}

Optimisation is implemented with AdamW for 3,200 updates, using windows of 112 characters, a peak learning rate of 0.0025 with warm up and cosine decay, weight decay of 0.012, gradient clipping at 1.0 and random seed 73. The checkpoint is selected by a weighted development criterion over letter accuracy, marked letter accuracy and auxiliary accuracy. Training requires no GPU. Figure~\ref{f:train} shows development accuracy.

\subsection{Lexical Decoding and Marking Styles}
Two forms of word evidence support the network. For 3,722 word types observed in annotated training text, empirical pattern frequencies enter the score with a weight of ten. For a further 15,581 words found in both training prose and the pronunciation lexicon, the network ranks the candidate patterns and the preferred candidate receives an additional score of five. Words are indexed by compact hashes to reduce storage.

The full style uses all of this evidence with frequent jazm, and the careful style removes predictions below a confidence threshold of 0.90. The reading style applies Urdu reading conventions and a sparse classifier for izafat to produce lighter marking. The vowels style retains only zabar, zer and pesh, while the experimental prose style raises vowel scores using the auxiliary head.

\subsection{Long Document Inference and Implementation}
Documents are divided at line breaks and after Urdu sentence punctuation. A longer span is processed in blocks of 1,024 characters with 56 characters of adjacent context, which matches the receptive field and avoids boundary effects inside the span. A final verification step rejects any output whose base text differs from the input.

The network is implemented in PyTorch and exported to ONNX for inference. A standalone HTML application implements the same network in WebAssembly and operates without a server. Browser and ONNX outputs are identical for all five styles on a mixed passage, and for the full style on the joined dense test.

\section{Experiments and Results}
\subsection{Evaluation Protocols}
Letter accuracy requires the exact mark bundle, including the blank label, at every scored letter. Word accuracy requires every letter of a word to be correct. Mark precision is the proportion of predicted marks that match the reference, and supplied vowel recall is the proportion of reference short vowels recovered at the same position. Dense data supports all four measures, whereas editorial data supports recall only, since an unmarked position may be either correct or merely unannotated.

Confidence intervals and paired gains are estimated with 2,000 bootstrap samples, resampling segments for dense data and files for editorial data. No test labels are used to train the network or to build the lexical tables. Decoding and segmentation were refined after initial aggregate test results had been observed, so the reported figures are treated as exploratory.

\subsection{Accuracy of Marking Styles}
\begin{table*}[t]\centering\small
\caption{Performance on the dense and editorial test sets.}\label{t:main}
\begin{tabular}{lrrrr}\toprule
System & Letter accuracy & Word accuracy & Mark precision & Editorial recall\\\midrule
No marks & 44.27\% & 18.51\% & not defined & 0.00\%\\
Neural network only & 89.38\% & 77.72\% & 85.81\% & 77.92\%\\
Word lookup only & 91.01\% & 84.65\% & 93.38\% & not measured\\
ZM full & \textbf{93.48\%} & \textbf{87.58\%} & 90.57\% & 59.84\%\\
ZM careful & 93.43\% & 86.89\% & 92.87\% & 45.29\%\\
ZM reading & 75.34\% & 32.36\% & 88.04\% & 63.20\%\\
ZM vowels & 71.01\% & 29.23\% & 88.46\% & 63.04\%\\
ZM prose & 85.88\% & 70.26\% & 79.66\% & \textbf{80.44\%}\\\bottomrule
\end{tabular}\end{table*}
Table~\ref{t:main} reports the principal results. The full style achieves 93.48\% letter accuracy, with a 95\% interval of 93.04 to 93.90, and 87.58\% word accuracy, with an interval of 86.96 to 88.20. It improves on word lookup by 2.47 points, with an interval of 1.99 to 2.97. The prose style gives the highest editorial recall of 80.44\%, with an interval of 76.73 to 83.87, at the cost of dense accuracy.

\begin{figure}[!t]\centering\includegraphics[width=\linewidth]{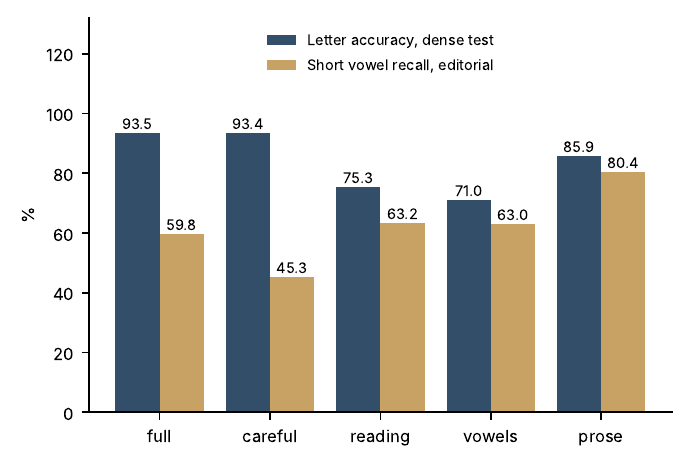}
\caption{Dense letter accuracy and editorial recall by marking style.}\label{f:styles}\end{figure}

The low dense scores of the reading and vowels styles largely reflect their deliberate omission of marks that the dense reference requires, so the styles should be compared according to their intended conventions, as illustrated in Figure~\ref{f:styles}.

\subsection{Ablation of Lexical Evidence}
To isolate the two forms of word evidence, the same neural scores are decoded with each table separately and with both. Table~\ref{t:abl} gives paired gains over the 531 test segments.

\begin{table}[!t]\centering\footnotesize\setlength{\tabcolsep}{3.5pt}
\caption{Ablation of lexical evidence.}\label{t:abl}
\resizebox{\linewidth}{!}{\begin{tabular}{lrrl}\toprule
Configuration & Letter & Word & Gain, 95\% interval\\\midrule
Neural only & 89.38\% & 77.72\% & reference\\
With candidates & 90.17\% & 79.46\% & 0.80, 0.66 to 0.94\\
With observed patterns & 92.69\% & 85.84\% & 3.31, 2.99 to 3.62\\
With both & 93.48\% & 87.58\% & 4.11, 3.76 to 4.47\\\bottomrule
\end{tabular}}\end{table}

\begin{figure}[!t]\centering\includegraphics[width=\linewidth]{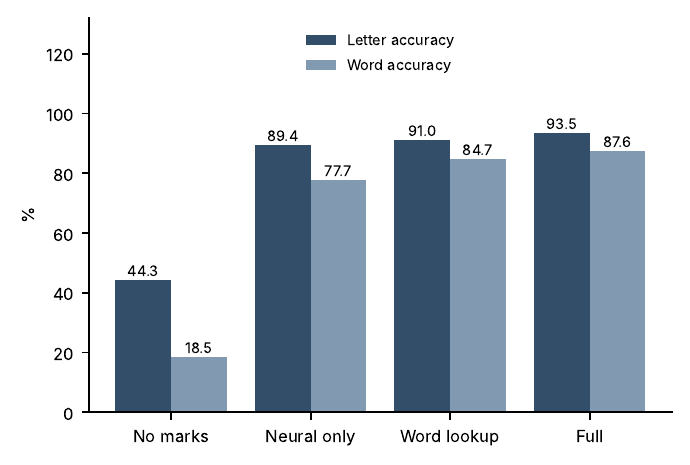}
\caption{Letter and word accuracy of the main components.}\label{f:abl}\end{figure}

Both sources yield gains whose intervals exclude zero. Observed patterns account for most of the improvement, whereas pronunciation candidates add a smaller amount by covering words absent from annotated text. Figure~\ref{f:abl} compares the principal components.

\subsection{Confidence and Error Analysis}
The effect of rejecting low confidence predictions is examined by varying the threshold of the full style, as shown in Table~\ref{t:thr}. This sweep is descriptive and is not used to select any setting.

\begin{table}[!t]\centering\small
\caption{Effect of the confidence threshold.}\label{t:thr}
\begin{tabular}{crrr}\toprule
Threshold & Letter & Precision & Marked letter\\\midrule
0.00 & 93.48\% & 90.57\% & 97.12\%\\
0.50 & 93.53\% & 90.86\% & 97.03\%\\
0.70 & 93.50\% & 91.71\% & 96.15\%\\
0.90 & 93.43\% & 92.87\% & 94.78\%\\
0.95 & 93.24\% & 93.34\% & 93.94\%\\
0.99 & 92.65\% & 94.15\% & 91.99\%\\\bottomrule
\end{tabular}\end{table}

Of the 2,245 letter errors in the full style, 1,692 or 75.4\% place a mark where the reference has none, 304 or 13.5\% omit a required mark and 249 or 11.1\% choose a different mark. The most frequent cases are additional zabar with 631 errors, jazm with 464 and zer with 390. Therefore, most disagreement arises from marking more densely than the reference, although the present data cannot separate genuine mistakes from differences of annotation convention.

\subsection{Comparative Analysis}
A comparative analysis is implemented on 40 dense excerpts selected by deterministic hashing, containing 1,490 letters and 417 words. The same unmarked input is supplied to ZM, two Interscript Urdu models\cite{interscript} and a quantized Qwen3.5 4B model.\cite{qwen} Editorial recall comes from 20 additional excerpts containing only 26 supplied short vowels, so it is indicative only.

\begin{table}[!t]\centering\footnotesize\setlength{\tabcolsep}{3.5pt}
\caption{Comparative analysis on the excerpt panel.}\label{t:cmp}
\begin{tabular}{lrrrr}\toprule
System & Letter & Word & Preserved & Recall\\\midrule
ZM full & 95.17\% & 89.21\% & 40 of 40 & 57.69\%\\
ZM prose & 90.13\% & 76.74\% & 40 of 40 & 84.62\%\\
Interscript 2.0 & 43.62\% & 3.36\% & 19 of 40 & 7.69\%\\
Interscript 2.1 & 42.48\% & 2.64\% & 31 of 40 & 3.85\%\\
Qwen3.5 4B & 38.72\% & 12.95\% & 3 of 40 & 23.08\%\\\bottomrule
\end{tabular}\end{table}

\begin{figure}[!t]\centering\includegraphics[width=\linewidth]{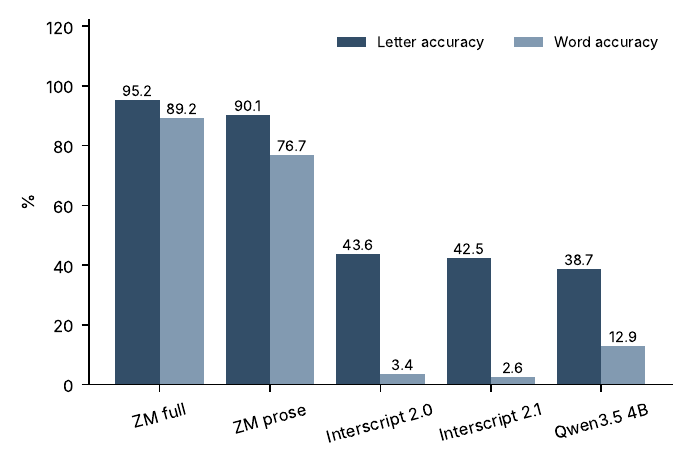}
\caption{Letter and word accuracy on the 40 dense excerpts.}\label{f:cmp}\end{figure}

Table~\ref{t:cmp} and Figure~\ref{f:cmp} describe transfer to one annotation convention on a small sample. The external systems may follow different conventions and were not tuned on this data, so the results do not establish general superiority over them.

\subsection{Word Familiarity and Long Documents}
\begin{figure}[!t]\centering\includegraphics[width=\linewidth]{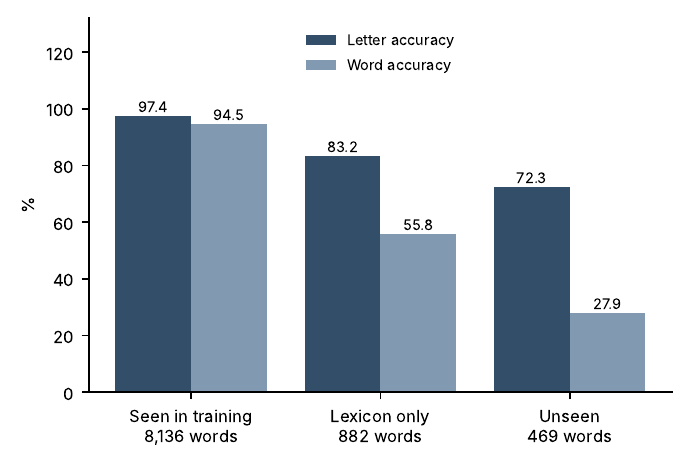}
\caption{Full style accuracy by word familiarity.}\label{f:fam}\end{figure}

Accuracy declines sharply as lexical support weakens, which identifies unfamiliar vocabulary as the principal source of difficulty. Words seen in annotated training text reach 97.37\% letter accuracy, words covered only by pronunciation candidates reach 83.23\% and words matching neither table reach 72.26\%, as shown in Figure~\ref{f:fam}.

With respect to document length, joining all dense test segments into 45,402 characters retains 93.48\% letter accuracy when sentence boundaries are respected, compared with 91.89\% for a continuous window that ignores them. Joined editorial groups totalling 593,633 characters give 80.02\% recall in the prose style, and a mixed file of 127,943 characters is processed with the source preserved.

\section{Discussion}
The results suggest a clear division of labour. The network supplies contextual predictions for any input, while word evidence resolves many familiar forms, and the ablation shows that observed usage is more informative than lexicon entries alone. Consequently, expanding annotated running text is likely to be more valuable than enlarging the lexicon, although this expectation has not been tested directly.

Furthermore, the trade off between dense accuracy and editorial recall indicates that no single marking style serves every purpose. The compact footprint, with an ONNX graph of 657 kilobytes and lexical priors of about one megabyte, makes offline deployment practical. However, the evidence concerns agreement with existing annotation, and benefits for readers or speech systems remain to be measured.

\section{Limitations}
The findings are subject to several constraints that guide their interpretation. The evaluation is exploratory because decoding was refined after initial test results were seen, and it rests on a historic dense corpus and one editorial source without an independent blind set, expert adjudication or replication across random seeds. Furthermore, rare names, new spellings, homographs and izafat remain difficult, the network observes only local context, editorial recall cannot reveal excessive marking and no downstream task is measured. Finally, a clear redistribution licence has not been identified for the historic resources, so permission should be obtained before redistribution or commercial use.

\section{Ethical Considerations}
Automatically restored marks can change perceived meaning, so human review is necessary for names, religious passages and published material. Source data rights must be respected, and raw editorial text is not redistributed.

\section{Conclusion}
This research implements ZM, a compact system for restoring diacritics in unmarked Urdu text, by combining a convolutional tagger of 159,824 parameters with lexical priors and a decoding layer that preserves the source. The full style achieves 93.48\% letter accuracy and 87.58\% word accuracy, with a gain of 4.11 points from lexical evidence, while the prose style recovers 80.44\% of editorial short vowels. Future work should collect a licensed and independently annotated test set, broaden lexical coverage and measure the effect of restoration on Urdu speech synthesis. In conclusion, the findings indicate that a small tagger supported by lexical priors can restore Urdu diacritics offline with 93.48\% letter accuracy, although unfamiliar words remain difficult and an independent blind evaluation is still required.

\end{document}